\documentclass[conference]{IEEEtran}

\usepackage{graphicx} \graphicspath{{figure/}}
\usepackage{cuted}
\usepackage{subcaption}
\usepackage{caption}
\usepackage{overpic,wrapfig}

\usepackage{amsmath,amssymb,mathtools}
\usepackage{siunitx}

\usepackage[linesnumbered,ruled,vlined]{algorithm2e}

\usepackage{acronym}
\usepackage{balance}
\usepackage{xspace}

\usepackage[dvipsnames,svgnames,x11names,table]{xcolor}
\usepackage{soul}
\usepackage{booktabs,tabularx,multirow,multicol,makecell}
\usepackage[normalem]{ulem}

\usepackage{pifont}

\usepackage[numbers]{natbib}

\usepackage[bookmarks=true]{hyperref}
\usepackage[capitalise,noabbrev,nameinlink]{cleveref}

\makeatletter
\DeclareRobustCommand{\onedot}{\futurelet\@let@token\@onedot}
\newcommand{\@onedot}{\ifx\@let@token.\else.\null\fi\xspace}
\makeatother

\crefname{algorithm}{Alg.}{Algs.}
\Crefname{algocf}{Algorithm}{Algorithms}
\crefname{section}{Sec.}{Secs.}
\Crefname{section}{Section}{Sections}
\crefname{table}{Tab.}{Tabs.}
\Crefname{table}{Table}{Tables}
\crefname{figure}{Fig.}{Figs.}
\Crefname{figure}{Figure}{Figures}
\crefname{equation}{Eq.}{Eqs.}
\Crefname{equation}{Equation}{Equations}
\crefname{appendix}{Appx.}{Appxs.}
\Crefname{appendix}{Appendix}{Appendices}

\definecolor{oursgray}{gray}{0.94}

\newcommand{\method}{ContactForge\xspace}

\acrodef{ppo}[PPO]{proximal policy optimization}
\acrodef{hoi}[HOI]{hand-object interaction}
\acrodef{ik}[IK]{inverse kinematics}

\newcommand\customparagraph[1]{\vspace{0.4em}\noindent\textbf{#1}}

\begin{document}

\title{\method: Amortizing Dexterous Skill Learning via Shared Contact Dynamics}
\title{\method: Amortizing Dexterous Skill Learning via a Shared Contact-Centric World Model\\[0.5em]\large\url{https://contactforge.github.io}}

\author{Author Names Omitted for Anonymous Review. Paper-ID [326]}

\author{\authorblockN{Lifang Liang\authorrefmark{1}}
\authorblockA{HEC Future Lab}
\and
\authorblockN{Leiyao Cui\authorrefmark{1}}
\authorblockA{HEC Future Lab}
\and
\authorblockN{Lecheng Ruan\authorrefmark{2}}
\authorblockA{HEC Future Lab}
\and
\authorblockN{Zihang Zhao\authorrefmark{2}}
\authorblockA{HEC Future Lab}
}




\maketitle

\begingroup
\renewcommand{\thefootnote}{\fnsymbol{footnote}}
\footnotetext[0]{\mbox{\textsuperscript{*} Equal contributors\quad
\textsuperscript{\textdagger} Corresponding authors.}}
\endgroup

\begin{strip}
    \vspace{-50pt}
    \centering
    \captionsetup{type=figure}
    \includegraphics[width=\linewidth]{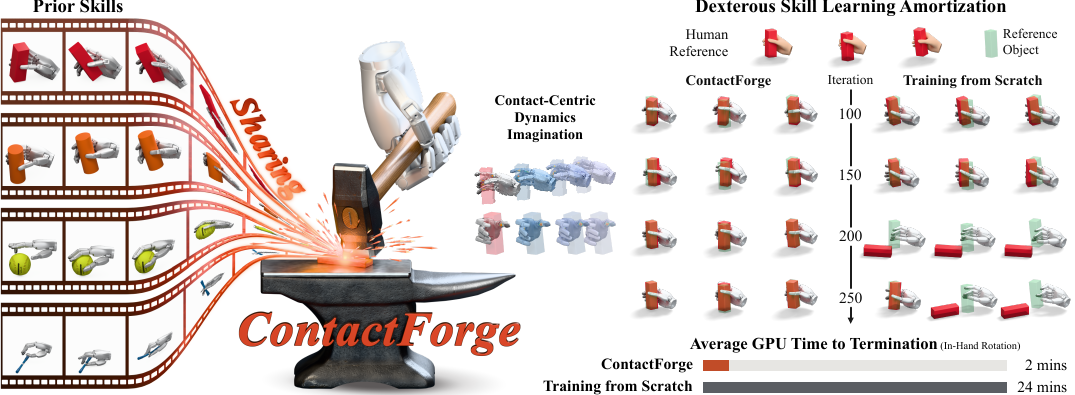}
    \caption{\textbf{Amortizing dexterous skill learning via shared contact dynamics.} \method accumulates physical knowledge from previously acquired skills into a shared contact-centric world model, which in turn enables efficient acquisition of novel dexterous skills by reusing this knowledge through differentiable imagination.}
    \label{fig:teaser}
\end{strip}

\begin{abstract}
Learning from human demonstrations is a promising approach to acquiring dexterous robotic skills. However, conventional model-free approaches implicitly encode physical interaction knowledge within policy parameters, limiting its reuse for subsequent skill acquisition. Our key insight is that diverse demonstrations share underlying hand-object contact dynamics that can be leveraged to amortize skill learning. Motivated by this insight, we propose \method, a framework that enables knowledge sharing across demonstration-specific policies through a shared contact-centric differentiable world model. By explicitly forecasting contact evolution, the world model captures reusable hand-object dynamics from interactions collected across policies. Each policy, in turn, is independently optimized by backpropagating through imagined trajectories in the shared model, thereby benefiting from experience acquired by other policies. This design decouples reusable physical knowledge from demonstration-specific control strategies, facilitating subsequent skill acquisition. Experiments on 100 pick-and-place and 60 in-hand rotation trajectories demonstrate that \method reduces the computational cost of dexterous skill acquisition, with more pronounced benefits in complex, contact-rich manipulation tasks. Furthermore, reusing learned contact dynamics substantially accelerates policy learning for unseen demonstrations compared to training from scratch. These results highlight shared contact dynamics as a promising foundation for scalable human-to-robot dexterous skill transfer.
\end{abstract}

\IEEEpeerreviewmaketitle

\section{Introduction}
Developing control strategies for dexterous robotic hands has been a longstanding pursuit in robotics, driven by their substantially richer manipulation capabilities compared to conventional parallel-jaw grippers~\cite{an2025dexterous,zhao2025embedding}. However, realizing their full potential remains challenging, as their high-dimensional action spaces and complex \acfp{hoi} make dexterous skill acquisition particularly difficult.

Learning from human demonstrations offers a promising avenue for addressing these challenges by leveraging the rich repertoire of human manipulation skills. Recent advances in \ac{hoi} capture~\cite{fan2023arctic,zhan2024oakink2,cui2026dexhoi} and motion retargeting~\cite{qin2022dexmv,yin2025geometric,wu2026toporetarget,pan2026spider} have made it increasingly feasible to transfer human demonstrations to robotic hands. The resulting motion references provide structured guidance for policy learning, alleviating the need to discover desired manipulation behaviors from scratch.

Despite these advances, translating retargeted demonstrations into physically feasible robot behaviors remains computationally expensive. Existing approaches predominantly employ model-free reinforcement learning to optimize tracking policies for either individual or multiple demonstrations~\cite{xu2025dexplore,li2025maniptrans,zhao2026dexmachina,luo2026dexmimic}. While effective, these approaches implicitly encode physical interaction knowledge within policy parameters, entangling it with learned control strategies and limiting its reuse for subsequent skill acquisition. Consequently, similar interaction dynamics may need to be learned repeatedly, resulting in redundant computation and limiting the scalability of dexterous skill learning.

We argue that hand-object contact dynamics provide a natural basis for such knowledge sharing, as contacts constitute the primary mechanism through which hand actions influence object motion~\cite{siciliano2008springer,zhao2025tac}. Although demonstrations may differ considerably in their motion trajectories and manipulation strategies, they often involve recurring contact processes, such as contact establishment, maintenance, and release. This common structure suggests that the physical knowledge governing \acp{hoi} can potentially be reused across demonstrations. We therefore hypothesize that sharing contact dynamics can facilitate more effective cross-demonstration learning.

Motivated by this hypothesis, we propose \method, a framework that amortizes the computational cost of dexterous skill learning through shared contact dynamics. Building upon a differentiable world model~\cite{liao2026supermimic}, \method introduces a shared contact-centric world model trained on interaction experiences pooled across demonstration-specific policies, as shown in \cref{fig:teaser}. Meanwhile, each policy is independently optimized by backpropagating through imagined trajectories generated by the shared world model. This design enables individual policies to benefit from physical knowledge accumulated across demonstrations while preserving their specialization in tracking individual demonstrations. 

We evaluate \method on 100 pick-and-place and 60 in-hand rotation trajectories in both joint and incremental skill acquisition settings. Compared to independent \acf{ppo} training and joint training with a shared world model without explicit contact modeling~\cite{schulman2017proximal,li2025maniptrans,liao2026supermimic}, \method reduces the computational cost of acquiring demonstration-specific skills. Furthermore, previously learned contact dynamics can be reused to accelerate policy learning for unseen demonstrations, reducing the marginal cost of subsequent skill acquisition.

Our main contributions are threefold:
\begin{itemize}
    \item We propose contact dynamics as a reusable knowledge source across diverse manipulation demonstrations, facilitating cross-demonstration knowledge sharing.
    \item We introduce \method, a framework that amortizes the computational cost of dexterous skill learning by sharing a contact-centric world model across demonstration-specific policy optimization processes.
    \item We demonstrate the effectiveness of \method in both joint and incremental skill acquisition settings, showing reduced computational costs and accelerated policy learning for unseen demonstrations.
\end{itemize}

\section{The \method Method}

\begin{figure*}[!t]
    \centering
    \includegraphics[width=\linewidth]{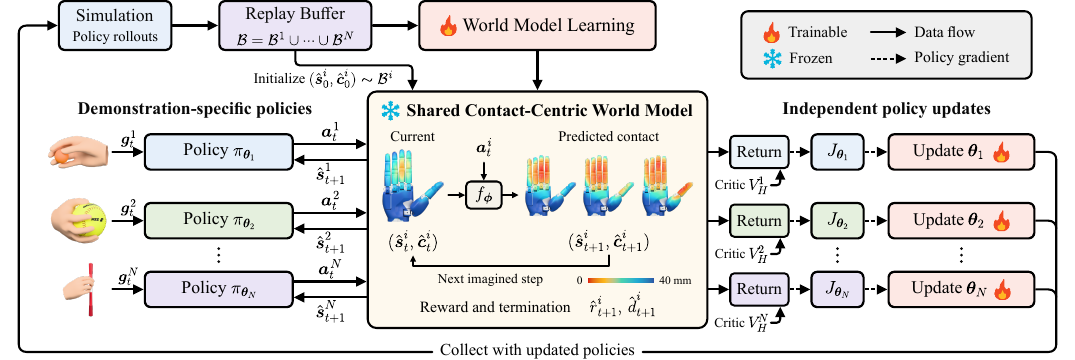}
    \caption{\textbf{Framework of \method.} Demonstration-specific policies collectively generate interaction experiences to train a shared contact-centric differentiable world model. Each policy is independently optimized by backpropagating through imagined rollouts of the frozen world model, enabling cross-demonstration knowledge sharing while preserving policy specialization.}
    \label{fig:framework}
\end{figure*}

\subsection{Problem Formulation}
\label{sec:problem_formulation}

Let $\mathcal{D}=\{\tau_i^{\mathrm{ref}}\}_{i=1}^{N}$ denote a collection of $N$ retargeted manipulation demonstrations, each specifying a reference trajectory of hand configurations and object poses. We formulate dexterous skill acquisition as a goal-conditioned partially observable Markov decision process (POMDP) with shared physical dynamics but distinct tracking objectives~\cite{sutton1998reinforcement}.

We decompose the observable physical state into hand and object states,
\begin{equation}
    \boldsymbol{s}_t =
    [\boldsymbol{s}_t^{\mathrm{h}}, \boldsymbol{s}_t^{\mathrm{o}}],
\end{equation}
where $\boldsymbol{s}_t^{\mathrm{h}}$ comprises the global hand pose, velocity, and acceleration, together with joint positions and velocities, and $\boldsymbol{s}_t^{\mathrm{o}}$ comprises the object pose and velocity. Let $\boldsymbol{\xi}$ denote the physical context, including object mass, inertia, and friction coefficients, which remains fixed within an episode but may vary across episodes. The complete physical state is thus given by $(\boldsymbol{s}_t,\boldsymbol{\xi})$, whereas the policy observes only $\boldsymbol{o}_t=\boldsymbol{s}_t$.

Each demonstration is associated with an independently parameterized tracking policy,
\begin{equation}
    \boldsymbol{a}_t^i =
    \pi_{\boldsymbol{\theta}_i}
    (\boldsymbol{o}_t^i,\boldsymbol{g}_t^i),
\end{equation}
where $\boldsymbol{g}_t^i$ denotes the reference goal derived from $\tau_i^{\mathrm{ref}}$. Each policy aims to reproduce the corresponding reference motion by maximizing its expected return, with demonstration-specific reward $r_{t+1}^i$ and termination indicator $d_{t+1}^i$.

While each policy directly controls the hand, its influence on object motion is mediated by hand-object contacts. Let $\boldsymbol{c}_t$ denote the contact state characterizing the current hand-object interaction configuration. We decompose the contact-mediated dynamics into two complementary mechanisms:
\begin{equation}
\begin{aligned}
    &\quad p_{\mathrm{phys}}(
    \boldsymbol{s}_{t+1}^{\mathrm{o}},\boldsymbol{c}_{t+1}
    \mid \boldsymbol{s}_t,\boldsymbol{a}_t,
    \boldsymbol{c}_t,\boldsymbol{\xi})\\
    &=
    \underbrace{
        p_{\mathrm{phys}}(
        \boldsymbol{c}_{t+1}
        \mid \boldsymbol{s}_t,\boldsymbol{a}_t,
        \boldsymbol{c}_t,\boldsymbol{\xi})
    }_{\text{Contact evolution}}
    \,\underbrace{
        p_{\mathrm{phys}}(
        \boldsymbol{s}_{t+1}^{\mathrm{o}}
        \mid \boldsymbol{s}_t,\boldsymbol{a}_t,
        \boldsymbol{c}_{t+1},\boldsymbol{\xi})
    }_{\text{Contact-conditioned object evolution}}.
\end{aligned}
\label{eq:contact}
\end{equation}
Although demonstration-specific policies induce distinct interaction distributions, both mechanisms are governed by the contact dynamics, independent of the demonstration index given the physical context. This decomposition motivates explicit contact modeling as a means of sharing physical knowledge across policies while preserving policy specialization.

\subsection{Hand-Centric Contact Representation}
\label{sec:contact_representation}

To facilitate contact dynamics learning across demonstrations, we adopt a hand-centric representation that captures the continuous geometric proximity between the hand and the object~\cite{taheri2020grab}. Let $\mathcal{V}_t^{\mathrm{h}}=\{\boldsymbol{v}_{t,k}^{\mathrm{h}}\}_{k=1}^{K}$ denote the hand mesh vertices and $\mathcal{M}_t^{\mathrm{o}}$ denote the object mesh surface at time $t$. We represent the contact state as a vertex-wise distance field
\begin{equation}
    \boldsymbol{c}_t = [c_{t,1},\ldots,c_{t,K}]^\top,
    \quad
    c_{t,k} =
    \min_{\boldsymbol{x}\in\mathcal{M}_t^{\mathrm{o}}}
    \|\boldsymbol{v}_{t,k}^{\mathrm{h}}-\boldsymbol{x}\|_2.
\end{equation}
Unlike binary contact representations, the continuous distance field captures geometric variations both within and beyond contact regions, implicitly encoding local object geometry relative to the hand. By anchoring the representation to the hand surface, it preserves consistent spatial semantics across demonstrations while remaining sensitive to variations in object geometry, facilitating shared contact dynamics learning across diverse objects and manipulation skills.

\subsection{Contact-Centric Differentiable World Model}

Following SuperMimic~\cite{liao2026supermimic}, we learn a differentiable surrogate of the simulator to enable efficient policy optimization through imagined rollouts, as shown in \cref{fig:framework}. To explicitly capture contact-mediated hand-object interactions, we incorporate the contact state into both the conditioning and prediction spaces of the world model:
\begin{equation}
    (\hat{\boldsymbol{s}}_{t+1},\hat{\boldsymbol{c}}_{t+1})
    = f_{\boldsymbol{\phi}}(
    \hat{\boldsymbol{s}}_t,\boldsymbol{a}_t,
    \hat{\boldsymbol{c}}_t,\boldsymbol{\xi}),
\end{equation}
where $\boldsymbol{\phi}$ denotes the shared world model parameters. Both predicted physical and contact states are autoregressively propagated, allowing the model to explicitly capture the continuous evolution of hand-object interactions. Since the policy directly observes the hand and object states, imagined observations are obtained as $\hat{\boldsymbol{o}}_t=\hat{\boldsymbol{s}}_t$.

To exploit the shared nature of contact-mediated dynamics, we train a single world model on interaction experiences pooled across demonstration-specific policies, forming a shared replay buffer $\mathcal{B}=\bigcup_{i=1}^{N}\mathcal{B}_i$.

Given a trajectory segment of length $L$ sampled from $\mathcal{B}$, we recursively predict physical and contact states using the recorded actions and minimize the multi-step prediction loss:
\begin{equation}
    \mathcal{L}_{\mathrm{wm}}(\boldsymbol{\phi})
    = \mathbb{E}_{\mathcal{B}}\Bigg[
    \sum_{j=1}^{L}\Big(
    \mathcal{L}_{\mathrm{s}}^{t+j}
    +\lambda_{\mathrm{c}}\mathcal{L}_{\mathrm{c}}^{t+j}+\mathcal{L}_{\mathrm{aux}}^{t+j}
    \Big)\Bigg],
\end{equation}
where $\mathcal{L}_{\mathrm{s}}$ penalizes physical state prediction errors, $\mathcal{L}_{\mathrm{aux}}$ supervises auxiliary prediction heads, and
\begin{equation}
    \mathcal{L}_{\mathrm{c}}^t =
    \|\hat{\boldsymbol{c}}_t-\boldsymbol{c}_t\|_2^2
\end{equation}
supervises contact forecasting. Explicitly conditioning on and forecasting continuous contact states introduces a contact-centric inductive bias into shared dynamics learning.

\subsection{Demonstration-Specific Policy Optimization}

With the shared contact-centric world model, each demonstration-specific policy is independently optimized through differentiable imagined rollouts. For policy $\pi_{\boldsymbol{\theta}_i}$, we initialize each imagined rollout with physical and contact states sampled from its replay buffer $\mathcal{B}_i$. At each imagined step, the policy generates an action conditioned on the predicted observation and reference goal, and the shared world model propagates both physical and contact states:
\begin{equation}
\begin{aligned}
    \boldsymbol{a}_t^i
    &= \pi_{\boldsymbol{\theta}_i}
    (\hat{\boldsymbol{o}}_t^i,\boldsymbol{g}_t^i),\\
    (\hat{\boldsymbol{s}}_{t+1}^i,\hat{\boldsymbol{c}}_{t+1}^i)
    &= f_{\boldsymbol{\phi}}(
    \hat{\boldsymbol{s}}_t^i,\boldsymbol{a}_t^i,
    \hat{\boldsymbol{c}}_t^i,\boldsymbol{\xi}^i).
\end{aligned}
\end{equation}

The tracking reward encourages the policy to reproduce the global hand pose, velocity, and acceleration, hand joint positions and velocities, as well as the object pose and velocity specified by the reference trajectory. The reference hand motion is obtained through \ac{ik}-based retargeting of human hand motion~\cite{zhao2025b}.

Following SuperMimic~\cite{liao2026supermimic}, we optimize each policy by maximizing the critic-bootstrapped return over an imagination horizon $H$:
\begin{small}
\begin{equation}
    \hat{J}_i(\boldsymbol{\theta}_i)
    = \mathbb{E}\Bigg[
    \sum_{t=0}^{H-1}\gamma^t w_t^i
    \hat{r}_{t+1}^i + \gamma^H w_H^i
    V_{\boldsymbol{\psi}_i}(
    \hat{\boldsymbol{s}}_H^i,\hat{\boldsymbol{c}}_H^i,
    \boldsymbol{g}_H^i,\boldsymbol{\xi}^i)
    \Bigg],
\end{equation}    
\end{small}
where $V_{\boldsymbol{\psi}_i}$ denotes the demonstration-specific critic, $\gamma$ is the discount factor, and $w_t^i$ is the differentiable survival weight initialized with $w_0^i=1$ and recursively updated as
$w_{t+1}^i=w_t^i(1-\hat{d}_{t+1}^i)$, with $\hat{d}_{t+1}^i$ denoting the predicted termination probability.
The critic is trained on generalized advantage estimation (GAE) targets computed from imagined rollouts.

During policy optimization, the world model parameters $\boldsymbol{\phi}$ remain fixed, and policy gradients are obtained by backpropagating the imagined return through the shared contact-centric dynamics. Training alternates between simulator experience collection, shared world model learning, and demonstration-specific policy optimization. This design enables each policy to exploit physical knowledge accumulated across demonstrations without sharing policy parameters or requiring explicit contact tracking objectives.

\begin{figure}[!t]
    \centering
    \includegraphics[width=\linewidth]{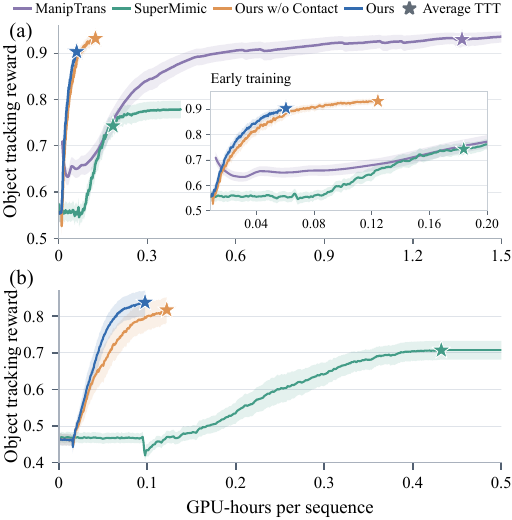}
    \caption{\textbf{Computational efficiency of joint skill acquisition.} Object tracking rewards as a function of GPU time per trajectory for (a) 80 pick-and-place and (b) 52 in-hand rotation demonstrations. Stars, colored to match each method, indicate the average GPU time to termination. Sharing dynamics accelerates skill acquisition, with contact modeling further improving computational efficiency.}
    \label{fig:joint_learning_object_reward}
\end{figure}

\begin{table}[!b]
\centering
\caption{Joint skill success rate (SR, \%) and average 
GPU time to termination (TTT, GPU-h).}
\label{tab:joint_training_sr}
\small
\setlength{\tabcolsep}{3pt}
\begin{tabular*}{\columnwidth}{@{\extracolsep{\fill}}lcccc}
\toprule
\multirow{2}{*}{Method}
& \multicolumn{2}{c}{Pick-and-Place}
& \multicolumn{2}{c}{In-Hand Rotation} \\
\cmidrule(lr){2-3}
\cmidrule(lr){4-5}
& SR $\uparrow$ & TTT $\downarrow$
& SR $\uparrow$ & TTT $\downarrow$ \\
\midrule
ManipTrans~\cite{li2025maniptrans}
& 97.5 & 1.37 & -- & -- \\
SuperMimic~\cite{liao2026supermimic}
& \textbf{100} & 0.18 & 84.6 & 0.43 \\
\method w/o Contact
& \textbf{100} & 0.12 & 80.8 & 0.12 \\
\textbf{\method (ours)}
& \textbf{100} & \textbf{0.06} & \textbf{88.5} & \textbf{0.10} \\
\bottomrule
\end{tabular*}
\end{table}

\section{Experimental Setup}

We evaluate \method in two complementary settings to investigate whether shared contact dynamics can amortize the cost of dexterous skill learning: (1) joint skill acquisition, which evaluates the benefits of sharing contact dynamics across concurrently learned skills, and (2) incremental skill acquisition, which examines whether previously learned contact dynamics can accelerate the acquisition of unseen skills.

\customparagraph{Dataset.}
We use human manipulation demonstrations from the DexHOI dataset~\cite{cui2026dexhoi}, which we segment into 100 pick-and-place and 60 in-hand rotation trajectories. The human hand motions are retargeted to the robotic hand through inverse kinematics to obtain reference trajectories for policy learning.

\customparagraph{Baselines.}
We consider three baselines to disentangle the benefits of differentiable policy optimization, shared dynamics learning, and explicit contact modeling:
\begin{itemize}
    \item \textbf{ManipTrans:} independently optimizes a tracking policy for each demonstration using PPO~\cite{schulman2017proximal,li2025maniptrans}.
    \item \textbf{SuperMimic:} independently trains a differentiable world model and tracking policy for each demonstration, without sharing dynamics across policies~\cite{liao2026supermimic}.
    \item \textbf{\method w/o Contact:} independently optimizes each policy but through a shared differentiable world model without contact dynamics.
\end{itemize}

\customparagraph{Evaluation Metrics.}
We evaluate skill acquisition in terms of success rate (SR) and computational efficiency. A trajectory is considered successfully tracked if the translational and rotational object tracking errors are below 20\,mm and $30^\circ$, respectively. To quantify computational efficiency, we measure the average GPU time to termination (TTT) per trajectory. For independent and joint skill acquisition, TTT is defined as
\begin{equation}
    \mathrm{TTT}_{\mathrm{ind}}
    = \frac{1}{N}\sum_{i=1}^{N} T_i,
    \quad
    \mathrm{TTT}_{\mathrm{joint}}
    = \frac{T_{\mathrm{joint}}}{N},
\end{equation}
where $T_i$ denotes the GPU time required to independently acquire the $i$-th skill, and $T_{\mathrm{joint}}$ denotes the total GPU time required to jointly acquire all $N$ skills. Both metrics account for the entire training process.

\customparagraph{Training Protocol.}
For world-model-based methods, independent training terminates once the policy satisfies the success criterion in two successive evaluations, whereas joint training terminates only when every policy has satisfied the criterion twice. Both settings are capped at 1,000 iterations, with early stopping based on relative improvement.

\begin{figure}[!t]
    \centering
    \includegraphics[width=\linewidth]{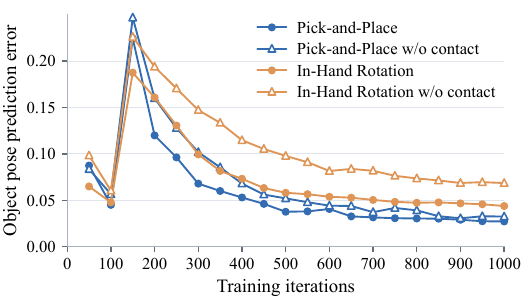}
    \caption{\textbf{Object pose prediction errors.} Contact modeling reduces prediction errors for both tasks, with more pronounced improvements in the challenging in-hand rotation task.}
    \label{fig:object_prediction}
\end{figure}

\begin{figure*}[!t]
    \centering
    \includegraphics[width=\linewidth]{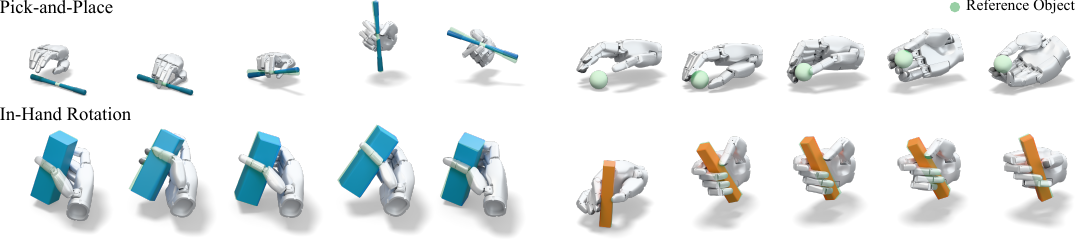}
    \caption{\textbf{Qualitative results.} Representative pick-and-place and in-hand rotation skills learned by \method.}
    \label{fig:qualitative}
\end{figure*}

\section{Results}

\subsection{Joint Skill Acquisition}

To investigate the benefits of sharing contact dynamics across demonstrations, we jointly optimize demonstration-specific policies for 80 pick-and-place and 52 in-hand rotation trajectories. We compare joint skill acquisition against independent skill learning on the same trajectories.

\begin{table}[!b]
\centering
\caption{Incremental skill success rate (SR, \%) and average 
GPU time to termination (TTT, GPU-h).}
\label{tab:incremental_training_sr}
\small
\setlength{\tabcolsep}{3pt}
\begin{tabular*}{\columnwidth}{@{\extracolsep{\fill}}lcccc}
\toprule
\multirow{2}{*}{Method}
& \multicolumn{2}{c}{Pick-and-Place}
& \multicolumn{2}{c}{In-Hand Rotation} \\
\cmidrule(lr){2-3}
\cmidrule(lr){4-5}
& SR $\uparrow$ & TTT $\downarrow$
& SR $\uparrow$ & TTT $\downarrow$ \\
\midrule
SuperMimic~\cite{liao2026supermimic}
& \textbf{100} & 0.095 & 87.5 & 0.393 \\
\method w/o Contact
& \textbf{100} & 0.035 & 87.5 & 0.064 \\
\textbf{\method (ours)}
& \textbf{100} & \textbf{0.033} & \textbf{100} & \textbf{0.034} \\
\bottomrule
\end{tabular*}
\end{table}

\customparagraph{Quantitative Results.}
As shown in \cref{tab:joint_training_sr}, all methods achieve near-perfect success rates on pick-and-place tasks, while world-model-based methods substantially reduce computational costs compared with \ac{ppo}-based ManipTrans. Sharing dynamics across demonstrations reduces TTT from 0.18 to 0.12 GPU-h, demonstrating the benefit of amortized dynamics learning. Explicit contact modeling further halves TTT to 0.06 GPU-h. Given the high computational cost of ManipTrans, we restrict its evaluation to pick-and-place tasks. For the more challenging in-hand rotation tasks, \method achieves the highest success rate of 88.5\% with the lowest TTT of 0.10 GPU-h, outperforming shared dynamics learning without contact modeling in both effectiveness and efficiency.

The learning curves in \cref{fig:joint_learning_object_reward} and object pose prediction errors in \cref{fig:object_prediction} provide further insights into these improvements. For pick-and-place, the contact-centric world model converges faster in terms of prediction accuracy but eventually achieves comparable errors to its counterpart without contact modeling, consistent with the reduced TTT at the same success rate. For in-hand rotation, explicit contact modeling improves both convergence speed and final prediction accuracy, consistent with the improvements in both TTT and success rate. These findings suggest that contact-centric dynamics modeling is particularly beneficial for complex manipulation skills involving frequent contact establishment and release, supporting our formulation of object evolution as a contact-mediated process (\cref{eq:contact}).

\customparagraph{Qualitative Results.}
\cref{fig:qualitative} presents representative dexterous manipulation skills acquired by \method. The learned policies exhibit diverse interaction behaviors, ranging from grasping to object reorientation. Despite variations in object geometry and contact configurations, the manipulated objects closely follow their reference trajectories. These examples illustrate how a single shared contact-centric world model supports diverse manipulation strategies while preserving demonstration-specific policy specialization.

\subsection{Incremental Skill Acquisition}

We further investigate whether accumulated physical knowledge can reduce the marginal computational cost of acquiring new skills. To this end, we evaluate \method on the remaining 20 pick-and-place and 8 in-hand rotation trajectories, none of which are used during joint training.

For each unseen demonstration, we initialize a new policy and reuse the world model obtained from joint skill acquisition. We initially freeze the pretrained world model and optimize only the policy for 100 training iterations, allowing the policy to exploit previously acquired physical knowledge. Subsequently, we follow the independent training protocol, updating both the world model and policy to accommodate previously unseen interactions.

As shown in \cref{tab:incremental_training_sr}, reusing previously learned dynamics substantially accelerates skill acquisition compared with training from scratch. For pick-and-place, both pretrained world models provide comparable acceleration, achieving a success rate of 100\,\% with TTT of 0.033 and 0.035 GPU-h with and without contact modeling, respectively. For in-hand rotation, contact modeling improves the success rate from 87.5\,\% to 100\,\% while reducing TTT from 0.064 to 0.034 GPU-h.

These improvements are consistent with the object pose prediction errors in \cref{fig:object_prediction}. For pick-and-place, both world models eventually achieve comparable prediction accuracy, explaining their similar effectiveness in subsequent skill acquisition. For in-hand rotation, the contact-centric world model retains a clear advantage in prediction accuracy, which translates into more effective knowledge reuse. These results suggest that explicitly modeled contact dynamics provide more transferable physical knowledge, particularly for complex manipulation skills involving frequent contact establishment and release.

\section{Conclusion}

We presented \method, a framework that amortizes dexterous skill learning through a shared contact-centric differentiable world model. By decoupling reusable physical knowledge from demonstration-specific control strategies, \method reduces the computational cost of joint skill acquisition and accelerates subsequent learning of unseen skills. Our results highlight hand-object contact dynamics as an effective knowledge-sharing interface, offering a promising foundation for scalable human-to-robot dexterous skill transfer.


\bibliographystyle{plainnat}
\bibliography{reference_header,references}

\end{document}